\documentclass[runningheads]{llncs}

\usepackage[year=2026]{accv}

\usepackage{accvabbrv}     
\usepackage{graphicx}
\usepackage{booktabs}
\usepackage{multirow}
\usepackage{array}
\usepackage{amsmath}
\usepackage{amssymb}
\usepackage{mathtools}
\usepackage{subcaption}
\usepackage{xcolor}
\usepackage[accsupp]{axessibility}
\usepackage[breaklinks,colorlinks,citecolor=accvblue]{hyperref}
\usepackage[capitalize]{cleveref}
\usepackage{orcidlink}

\graphicspath{{figures/}{imgs/}}

\newcommand{\R}{\mathbb{R}}
\newcommand{\bx}{\mathbf{x}}
\newcommand{\bp}{\mathbf{p}}
\newcommand{\bq}{\mathbf{q}}
\newcommand{\bfs}{\mathbf{s}}
\newcommand{\bv}{\mathbf{v}}
\newcommand{\bR}{\mathbf{R}}
\newcommand{\bT}{\mathbf{T}}
\newcommand{\bV}{\mathbf{V}}
\newcommand{\bW}{\mathbf{W}}
\newcommand{\bQ}{\mathbf{Q}}
\newcommand{\bK}{\mathbf{K}}

\newcommand{\bS}{\mathbf{S}}

\newcommand{\archParams}{1.88\,M}   
\newcommand{\archC}{14}             
\newcommand{\archBlocks}{4}         
\newcommand{\archMamba}{4}          
\newcommand{\archHeads}{4}          
\newcommand{\archDh}{8}             
\newcommand{\archDmamba}{256}       

\newcommand{\releaseurl}{\url{https://github.com/lumiad-bv/MambaSplat-4D}}

\begin{document}

\title{MambaSplat-4D: Rotation-Invariant 4D Classification of
       Gaussian Splatting Sequences}
\titlerunning{MambaSplat-4D}
\author{Alessandro Verdiesen \and
        H.~Peter Hofstee \and
        Zaid Al-Ars}
\authorrunning{A.~Verdiesen et al.}
\institute{Delft University of Technology, Delft, The Netherlands}

\maketitle

\begin{center}
  \includegraphics[width=0.8\linewidth,trim=8 172 8 168,clip]{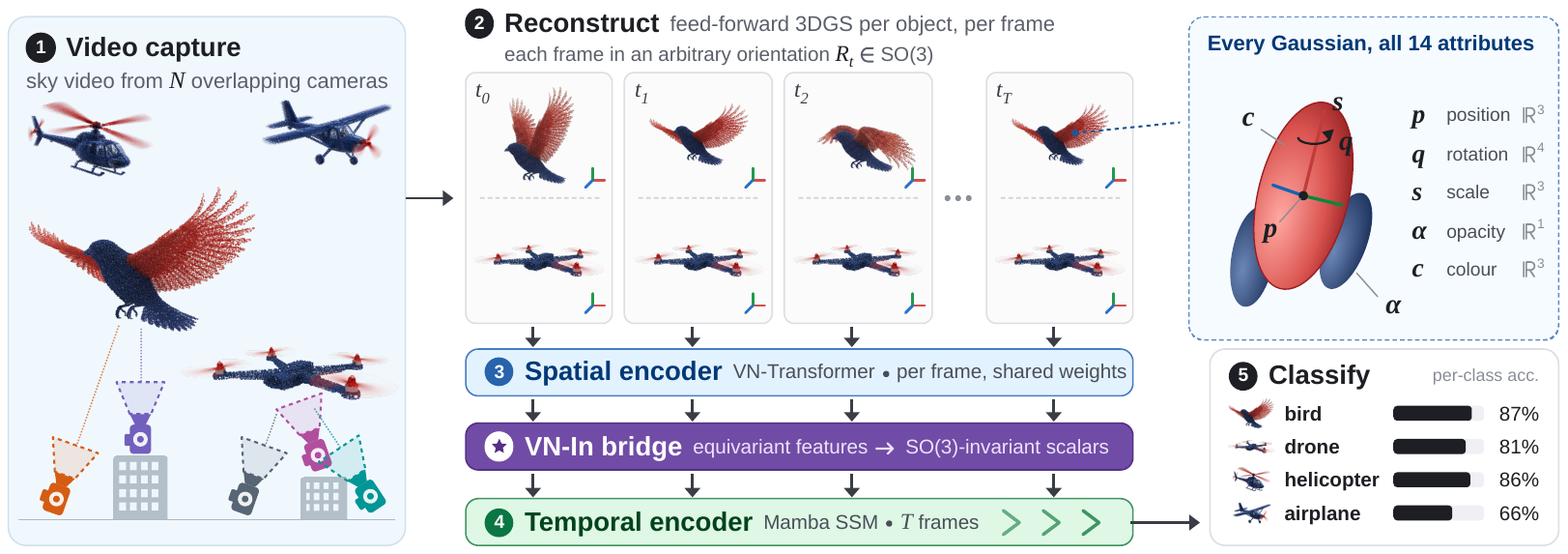}
  \captionof{figure}{\textbf{MambaSplat-4D overview}}
  \label{fig:teaser}
\end{center}

\begin{abstract}
While 3D Gaussian Splatting (3DGS) has revolutionized real-time rendering, its potential for spatial-temporal understanding remains underexplored. Feed-forward 3DGS now enables near-real-time per-frame reconstruction from multi-view images, making temporal sequences of Gaussian Splats a practical representation for dynamic scene modeling, yet existing methods either use point clouds, lack guaranteed rotation invariance, or cannot handle temporal sequences. We present \textbf{Mamba\-Splat-4D}, a rotation-invariant architecture operating directly on the full $14$-parameter feed-forward 3DGS representation (position, quaternion, scale, opacity, and DC color) in three stages: a Gaussian Lifting procedure maps all coefficients into an equivariant feature space, where a Vector Neuron transformer captures inter-Gaussian relationships; the VN-In bridge, a learned equivariant-frame projection at the spatial--temporal boundary, converts these features into rotation-invariant scalars, recovering up to the $3C{-}3$ independent $\mathrm{SO}(3)$ invariants when the pooled feature is full-rank; and a Mamba state-space model encodes temporal dynamics in linear time, enabling efficient classification of dynamic Gaussian Splat sequences. The projection is invariant for any learned frame, so predictions are invariant by construction under arbitrary (per-frame) $\mathrm{SO}(3)$ rotations. On static 3DGS benchmarks VN-In is level with the VNStdFeature bridge at a matched ${\sim}27$k bridge budget, and on temporal 4D benchmarks it reaches VNStdFeature's accuracy with $75\times$ fewer bridge parameters. To enable evaluation of temporal 3DGS classification, we release AeroSplat-4D, a synthetic dataset pairing temporal 4DGS sequences with aerial object classes, with its generation pipeline, the MambaSplat-4D architecture, and evaluations.

\end{abstract}
\section{Introduction}
\label{sec:intro}

Understanding 3D scenes underpins autonomous navigation, robotics, augmented reality, and digital twins. 3D Gaussian Splatting (3DGS)~\cite{kerbl_3d_2023} has emerged as a powerful explicit, differentiable scene representation, encoding each primitive with 14 parameters (position, unit quaternion, anisotropic scale, opacity, and spherical-harmonic color). Beyond photorealistic rendering, these attributes form a compact geometric and radiometric fingerprint of the underlying shape. The rapid adoption of 3DGS for dynamic scenes~\cite{wu20244dgaussians,yang2024deformable3dgs}, autonomous driving~\cite{yan2024street}, and robotic manipulation~\cite{zheng2024gaussiangrasp} has demonstrated that temporal sequences of Gaussians naturally encode object dynamics. Classifying objects directly from their Gaussian representations therefore promises end-to-end geometric reasoning without intermediate mesh or voxel conversion, valuable in safety-critical domains such as aerial object identification, anomaly detection, and activity recognition. Yet, to our knowledge, no existing method exploits these dynamic attributes while remaining invariant by construction to arbitrary rotations.

However, three shortcomings prevent direct classification from Gaussian representations. First, existing point cloud methods~\cite{charles_pointnet_2017,qi_pointnet_2017,zhao2021point,deng_vector_2021,liang_pointmamba_2024} do not exploit the full set of Gaussian attributes, retaining only xyz positions and ignoring orientation, scale, opacity, and color. Second, none of them guarantees rotation invariance; data augmentation offers only approximate robustness at significant training cost. Third, no method addresses temporal 3DGS classification, \ie sequences of varying Gaussian cardinality whose dynamics must be modeled while preserving rotation invariance across frames.

We introduce MambaSplat-4D, a rotation-invariant architecture for classifying both static and temporal 3DGS representations, built on one principle: lift the full 14-dimensional Gaussian parameterization into an equivariant feature space, then extract invariants at a single principled boundary. Each Gaussian's quaternion and anisotropic scale define three oriented, scaled principal axes that co-rotate under $\mathrm{SO}(3)$ and can therefore serve as equivariant lifting vectors in the Vector Neuron~(VN) framework~\cite{deng_vector_2021}. We adopt VN-Transformer~\cite{assaad2023vntransformer} as the spatial encoder because its Frobenius inner-product attention captures inter-Gaussian relationships equivariantly, and its early-fusion mechanism accommodates the non-spatial Gaussian attributes (opacity, Spherical Harmonics coefficients) alongside equivariant spatial features. MambaSplat-4D pursues three objectives: (1)~exploit all 14 attributes equivariantly, (2)~recover as many independent $\mathrm{SO}(3)$ invariants as the rank of the pooled feature allows, up to the $3C{-}3$ bound, at the spatial--temporal boundary, and (3)~model class-discriminative temporal dynamics (\eg the wing-beat periodicity observable at $30$\,FPS) efficiently via a causal state-space model. As shown in \cref{fig:teaser}, temporal Gaussian-Splat sequences of aerial objects, reconstructed at arbitrary per-frame orientations, are encoded frame-by-frame by a VN-Transformer, projected to $\mathrm{SO}(3)$-invariant scalars by the VN-In Bridge, and aggregated by a Mamba SSM, yielding identical predictions under any per-frame rotation. \newline
\newline

\noindent{\textbf{Contributions.}}
\begin{itemize}
  \item[(i)] \textbf{Gaussian Lifting.}
    Four co-rotating lifting vectors from quaternion-derived principal axes enable equivariant Vector Neuron processing of the full 14-parameter feed-forward 3DGS representation (position, quaternion, scale, opacity, DC color; higher-order SH are not modeled) for the first time.
    (\cref{sec:lifting})

  \item[(ii)] \textbf{VN-In Bridge.}
    We place the VN-In operator of Deng~\etal~\cite{deng_vector_2021} (their Eqs.~14--15) at the spatial--temporal boundary of a 4DGS pipeline: the projection is $\mathrm{SO}(3)$-invariant for any learned frame, recovers up to $3C{-}3$ independent invariants when the pooled feature is full-rank, and matches VNStdFeature on temporal AeroSplat-4D with $75\times$ fewer bridge parameters (\cref{tab:bridge}).
    (\cref{sec:bridge})

  \item[(iii)] \textbf{End-to-End 4D Pipeline.}
    We combine a VN-Transformer spatial encoder with a Mamba state-space model (SSM) temporal encoder via the VN-In bridge, trained end-to-end without pre-training.
    (\cref{sec:temporal,sec:experiments})

  \item[(iv)] \textbf{Evaluation.}
    We introduce \textbf{AeroSplat-4D}, a temporal 3DGS dataset of four aerial classes over $91$ identity-disjoint assets, and release its generation pipeline, code, models, and a license-clean $52$-asset subset\footnote{All results use the $91$ assets, sourced from Sketchfab and GrabCAD. $52$ are redistributed; the rest are excluded because their licenses do not permit redistribution. Weights trained on the full set are released under CC BY-NC 4.0.} (\releaseurl), and evaluate under a four-setting rotation protocol separating architectural invariance from augmentation: non-invariant baselines collapse under rotation (\eg $79.4\%\!\to\!6.3\%$ on MSR-Action3D) while ours stays flat across the $z$-trained protocols.
    (\cref{sec:benchmark,sec:results})
\end{itemize}

\section{Related Work}
\label{sec:related}

\noindent\textbf{Point Cloud Classification.}
Point cloud classification has progressed from PointNet~\cite{charles_pointnet_2017} and PointNet++~\cite{qi_pointnet_2017} through graph-based DGCNN~\cite{wang2019dgcnn} to attention-based Point Transformer~\cite{zhao2021point} and PCT~\cite{guo2021pct}, with self-supervised pre-training (Point-MAE~\cite{pang2022pointmae}, Point-BERT~\cite{yu2022pointbert}) improving performance further. All operate on xyz coordinates alone, discarding the rich geometric and radiometric attributes of 3DGS, and none provides rotation invariance.

\noindent\textbf{Rotation-Invariant/Equivariant 3D Learning.}
Tensor Field Networks~\cite{thomas2018tfn} and $\mathrm{SE}(3)$-Transformers~\cite{fuchs2020se3transformers} achieve equivariance via spherical harmonics at high computational cost; Vector Neurons (VN)~\cite{deng_vector_2021} offer a lightweight alternative treating 3D vectors as features (VN-DGCNN, VN-PointNet baselines), and VN-Transformer~\cite{assaad2023vntransformer} extends VN with Frobenius-inner-product attention over non-spatial attributes. Local rotation-invariant convolutions~\cite{zhang2019riconv,li2021riconv2} and surface-aware RISurConv~\cite{zhang2024risurconv} have also been explored. All operate exclusively on xyz point clouds. \emph{Learned frames.} The equivariant-to-invariant step has a lineage of its own: Deng~\etal~\cite{deng_vector_2021} introduce two learned-frame heads, VN-In (projection of equivariant features onto a learned equivariant frame, their Eqs.~14--15) and VNStdFeature; frame averaging~\cite{puny2022frame} and learned canonicalization~\cite{kaba2023canonicalization} make the same move at the input or network level by predicting a canonical frame and averaging or re-expressing the data in it. Our bridge \emph{is} Deng~\etal's VN-In operator; our contribution is its placement at the spatial--temporal boundary of a 4DGS pipeline, plus the Gaussian Lifting that extends VN to the full 3DGS representation.

\noindent\textbf{3DGS Understanding and Classification.}
Gaussian-MAE~\cite{ma_shapesplat_2025} pre-trains a masked autoencoder on ShapeSplat 3DGS representations to learn classification-ready embeddings; MACGS~\cite{zhang2025macgs} showed that Gaussian attributes such as scale resolve classification ambiguities (\eg wire-like vs.\ flat surfaces); SceneSplat~\cite{scenesplat2024} extends 3DGS understanding to the scene level. None is rotation-invariant, handles temporal sequences, or exploits equivariance.

\noindent\textbf{Temporal 3D/4D Recognition.}
MeteorNet~\cite{liu2019meteornet} and P4Transformer~\cite{fan2021p4transformer} pioneered 4D point cloud video recognition via cross-frame ball-query/KNN correspondences; PSTNet~\cite{fan_pstnet_2022} added spatio-temporal convolutions and SequentialPointNet~\cite{li2023sequentialpointnet} hyperpoint-based sequence modeling. Mamba4D~\cite{mamba4d2024} applied linear-time state-space models~\cite{gu2024mamba} to temporal point clouds, and SSMs in vision (Vim~\cite{zhu2024vim}, VMamba~\cite{liu2024vmamba}, PointMamba~\cite{liang_pointmamba_2024}) confirm competitive accuracy at linear cost. All operate on xyz point clouds; none processes 3DGS sequences or combines equivariant spatial encoding with SSM temporal modeling---to our knowledge, MambaSplat-4D is the first to fill both gaps~(\cref{fig:teaser}).

\noindent\textbf{Benchmarks and rotation protocol.}
We construct \textbf{AeroSplat-4D}, the first temporal 3DGS benchmark for aerial objects (\cref{sec:benchmark}), and evaluate under the rotation protocol of~\cite{deng_vector_2021}: \textbf{z/z} (train/test with $z$-axis augmentation), \textbf{z/SO(3)} (train $z$, test uniform $\mathrm{SO}(3)$, the critical stress test), \textbf{SO(3)/SO(3)} (full $\mathrm{SO}(3)$ for both), plus \textbf{z/SO(3)pf}, rotating each frame independently. Only architecturally invariant methods survive z/SO(3) and z/SO(3)pf.

\section{Method}
\label{sec:method}

\begin{figure}[tb]
  \centering
  \includegraphics[width=\linewidth]{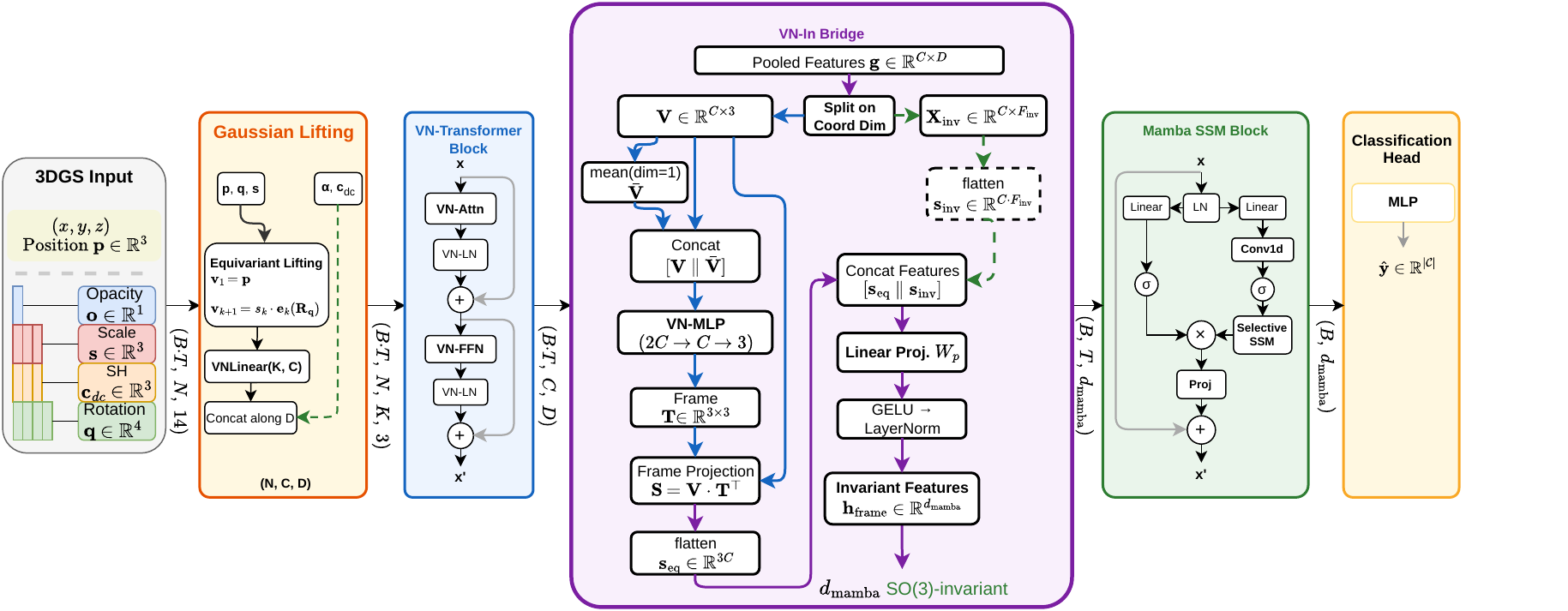}
  \caption{\textbf{MambaSplat-4D pipeline.} Each Gaussian is lifted into $4$ equivariant vectors, processed by a VN-Transformer, pooled per frame, projected to invariant scalars via the VN-In Bridge, and fed to a Mamba SSM; the pipeline is $\mathrm{SO}(3)$-invariant by construction.}
  \label{fig:pipeline}
\end{figure}

MambaSplat-4D extracts rotation-invariant representations from the full 3DGS parameterization in four stages (\cref{fig:pipeline}): Gaussian Lifting maps raw attributes to equivariant vectors (\cref{sec:lifting}); a VN-Transformer captures inter-Gaussian relationships equivariantly (\cref{sec:spatial}); the VN-In Bridge projects onto a learned frame, yielding rotation-invariant scalars (\cref{sec:bridge}); and a Mamba SSM encodes temporal dynamics over the scalar sequence (\cref{sec:temporal}). Invariance rests on one mechanism, the equivariant-to-scalar projection at the spatial--temporal boundary: all operations before it are $\mathrm{SO}(3)$-equivariant, all after trivially invariant over scalars.

\noindent\textbf{Preliminaries.} A function $f$ is $\mathrm{SO}(3)$-\emph{equivariant} when $f(\bR\bx) = \bR f(\bx)$ for all $\bR \in \mathrm{SO}(3)$, and $\mathrm{SO}(3)$-\emph{invariant} when $f(\bR\bx) = f(\bx)$ for all $\bR \in \mathrm{SO}(3)$; compositions of equivariant maps remain equivariant, so stacked equivariant blocks (\cref{sec:lifting,sec:spatial}) preserve a single invariance guarantee at the network head (\cref{sec:bridge}). An external rotation $\bR \in \mathrm{SO}(3)$ acts on a Gaussian primitive by
\begin{equation}
  \bp \mapsto \bR\bp, \qquad \boldsymbol{\Sigma} \mapsto \bR\boldsymbol{\Sigma}\bR^\top, \qquad \{\bfs, \alpha, \mathbf{c}_\text{dc}\}\ \text{fixed}
  \label{eq:gaussian_rotation}
\end{equation}
where $\boldsymbol{\Sigma} = \bR_\bq\,\mathrm{diag}(\bfs)^2\,\bR_\bq^\top$ is the covariance built from quaternion $\bq$ and scale $\bfs$ (scalar-first convention $(w,x,y,z)$). VN feature tensors store each channel as a \emph{row} 3-vector, so the column rule $\bv\mapsto\bR\bv$ becomes $\bV\mapsto\bV\bR^\top$ throughout.

\subsection{Gaussian Lifting}
\label{sec:lifting}

Gaussian Lifting converts each Gaussian into $K$ co-rotating 3-vectors plus $d_\text{inv}$ invariant scalars, with $(K, d_\text{inv})$ set by the attribute mode: letters denote attributes ($C$ center, $O$ opacity, $\mathrm{SH}$ color, $S$ scale, $R$ quaternion), and modes range from positions-only $E(C)$ ($K{=}1$, $d_\text{inv}{=}0$) to the full $14$-parameter $E(X)$ ($K{=}4$, $d_\text{inv}{=}4$); the supplementary tabulates all six. Scale is equivariant whenever a quaternion is present (it modulates the orientation axes) and invariant otherwise.

With positions centered per frame, $\bp' = \bp_i - \bar{\bp}$ (yielding translation invariance), the $K$ lifting vectors are
\begin{equation}
  \bv_1 = \bp', \qquad \bv_{k+1} = s_k \cdot \bR_\bq[:,k], \quad k \in \{1,2,3\}
  \label{eq:lifting}
\end{equation}
with all four vectors retained when $K{=}4$ and only $\bv_1$ when $K{=}1$. $\bR_\bq$ is the rotation matrix of the Gaussian's quaternion; its columns are the principal axes, weighted by the scale components. Since $\bR_\bq$ depends on $\bq$ only through the rotation it represents, the lifting is invariant to the sign ambiguity $\bq \mapsto -\bq$ (the $\mathcal{S}^3$ double cover), a common source of bugs in 3DGS pipelines. Under an external rotation, every vector transforms as $\bv_k \mapsto \bR\bv_k$ (\cref{eq:gaussian_rotation}), confirming equivariance; scale magnitudes are unchanged.

The mode's $d_\text{inv}$ invariant scalars are concatenated along the auxiliary coordinate dimension:
\begin{equation}
  \bx \leftarrow \big[\bx \;\|\; \text{expand}([\alpha, \mathbf{c}_{\text{dc}}])\big] \in \R^{N \times C \times D}, \qquad D = 3 + d_{\text{inv}}
  \label{eq:invariant_injection}
\end{equation}
For $E(X)$, $d_{\text{inv}}{=}4$ (opacity plus three SH DC color channels), yielding $D{=}7$: three equivariant spatial coordinates plus four invariant ones. Only the rotation-invariant order-0 (DC) SH term enters; higher-order SH coefficients transform under Wigner-D matrices and are not modeled.

\subsection{VN-Transformer Spatial Encoder}
\label{sec:spatial}

The spatial encoder stacks $\archBlocks$ VN-Transformer blocks, each a VNAttention sublayer followed by a VN-FFN sublayer with post-norm residual connections ($\bx\leftarrow\text{VNLayerNorm}(\text{sublayer}(\bx))+\bx$). Attention scores are computed via the Frobenius inner product, which is rotation-invariant by construction:
\begin{equation}
  a_{ij} = \frac{1}{\sqrt{d_h \cdot D}} \sum_{c=1}^{d_h} \sum_{k=1}^{D} Q_{i,c,k} \cdot K_{j,c,k}
  \label{eq:frobenius_attn}
\end{equation}
Under the row-vector convention of \cref{sec:method}, an external rotation acts as $\bQ \mapsto \bQ\bR^\top$, $\bK \mapsto \bK\bR^\top$; since $\langle \bQ\bR^\top, \bK\bR^\top \rangle_F = \text{tr}(\bR\bQ^\top \bK\bR^\top) = \text{tr}(\bQ^\top \bK \bR^\top\bR) = \text{tr}(\bQ^\top \bK)$, the attention weights are unchanged under rotation.

Each block uses VN-ReLU (an equivariant nonlinearity with learned channel mixing), norm-based VN-LayerNorm, and a VN-FFN with $4\times$ expansion~\cite{deng_vector_2021,assaad2023vntransformer}. No positional encoding is needed: position enters through the lifted centroid vectors.

After the final block, a masked weighted mean pool over $N$ Gaussians produces a single global descriptor per frame, followed by a learnable VNLinear remixing $\bW_\text{pool} \in \R^{C \times C}$.

\subsection{VN-In Bridge: Invariant Extraction at the Spatial--Temporal Boundary}
\label{sec:bridge}

The central challenge at the equivariant-to-scalar boundary is extracting as many independent invariants as possible: $C$ vectors in $\R^3$ carry $3C$ degrees of freedom, of which the $\mathrm{SO}(3)$ orbit accounts for 3, leaving $3C{-}3$ independent invariants for vectors in general position---an upper bound on what any invariant map can recover. The bridge is the VN-In operator of Deng~\etal~\cite{deng_vector_2021} (their Eqs.~14--15), restated here in our notation.

\noindent\textbf{Step 1: Split.}
\begin{equation}
  \bV = \mathbf{g}_{:,:,1:3} \in \R^{C \times 3} \;\text{(equivariant)}, \qquad
  \bx_{\text{inv}} = \mathbf{g}_{:,:,4:D} \in \R^{C \times d_{\text{inv}}} \;\text{(invariant)}
  \label{eq:split}
\end{equation}

\noindent\textbf{Step 2: Learned equivariant frame.}
\begin{align}
  \bar{\bV} &= \frac{1}{C}\sum_{c=1}^{C} \bV_c, \qquad
  \mathbf{h}_1 = \mathrm{LReLU}_{0.2}\big(\mathrm{VNLin}_{2C\to C}([\bV \;\|\; \bar{\bV}])\big) \label{eq:frame_h1} \\
  \mathbf{h}_2 &= \mathrm{LReLU}_{0.2}\big(\mathrm{VNLin}_{C\to C}(\mathbf{h}_1)\big), \qquad
  \bT = \mathrm{VNLin}_{C\to3}(\mathbf{h}_2) \label{eq:frame}
\end{align}
where $\mathrm{VNLin}_{a\to b}$ is a VNLinear layer mixing $a$ input channels into $b$ output channels and $\mathrm{LReLU}_{0.2}$ is VN-LeakyReLU with slope $0.2$. Since every layer is equivariant, the frame transforms under the row-vector convention (\cref{sec:method}) as $\bT \mapsto \bT\bR^\top$.

\noindent\textbf{Step 3: Frame projection.}
\begin{equation}
  \bS = \bV \cdot \bT^\top \in \R^{C \times 3}, \qquad S_{c,i} = \langle \bV_c, \bT_i \rangle
  \label{eq:projection}
\end{equation}
The projection is invariant because $(\bV\bR^\top)(\bT\bR^\top)^\top = \bV\bR^\top\bR\bT^\top = \bV\bT^\top$, with no assumptions on $\bT$ (neither orthonormality nor full rank is required).

\noindent\textbf{Step 4: Concat and project.}
\begin{equation}
  \mathbf{h}_{\text{frame}} = \text{LayerNorm}\big(\text{GELU}(\bW_p\, [\text{flat}(\bS) \;\|\; \text{flat}(\bx_{\text{inv}})] + \mathbf{b}_p)\big) \in \R^{d_{\text{mamba}}}
  \label{eq:bridge_proj}
\end{equation}

\noindent\textbf{What rank governs.} \Cref{eq:projection} is invariant for \emph{any} $\bT$; the rank of the pooled feature $\bV$ governs only how many of the $3C{-}3$ invariants the $3C$ scalars \emph{recover}, not whether the output is invariant. With the four lifting vectors of $E(X)$ the pooled $\bV$ is full-rank (rank $3$) and the projection approaches the bound; with positions only ($E(C)$) it has rank $2$, so fewer invariants are recovered and the frame-generating MLP is ill-conditioned: small perturbations of $\bV$ re-orient $\bT$, amplifying the $O(\varepsilon)$ bias term discussed next. This conditioning effect, not a loss of invariance, is behind the larger residual drift of $E(C)$ measured in \cref{sec:results}. L2-norm pooling, by contrast, extracts only $C$ invariants regardless of rank.

\paragraph{Full pipeline rotation invariance.}
\label{sec:proof}
We partition the pipeline into Part A (Gaussian Lifting through per-frame pooling), Part B (the VN-In bridge), and Part C (Mamba and the classification head). With bias-free VNLinear~\cite{deng_vector_2021}, Part A is a composition of exactly $\mathrm{SO}(3)$-equivariant maps (\cref{eq:lifting,eq:frobenius_attn}); Part B converts equivariance into invariance by the assumption-free identity of \cref{eq:projection}; and Part C acts on scalars. Hence, in exact arithmetic,
\begin{equation}
  f(\bR \circ \mathcal{G}^T) = f(\mathcal{G}^T) \qquad \forall\, \bR \in \mathrm{SO}(3),
  \label{eq:full_invariance}
\end{equation}
where $\mathcal{G}^T$ is the temporal sequence of $T$ frames and $\bR\circ\mathcal{G}^T$ their joint rotation (\cref{eq:gaussian_rotation}). Our trained checkpoints use VN-LinearWithBias~\cite{assaad2023vntransformer} with $\varepsilon\approx10^{-6}$ for accelerator stability, making invariance exact up to an $O(\varepsilon)$ term bounded in the supplementary and verified in \cref{sec:results}.

\subsection{Mamba Temporal Encoder}
\label{sec:temporal}

The per-frame invariant descriptors $\mathbf{h}_\text{frame} \in \R^{d_\text{mamba}}$ form a length-$T$ sequence, to which we add standard sinusoidal positional encodings~\cite{vaswani_attention_2017}. The temporal encoder consists of $L_\text{mamba}{=}\archMamba$ Mamba blocks with pre-norm residual connections and stochastic depth (DropPath):
\begin{equation}
  \mathbf{r}^{(\ell)} = \text{DropPath}(\mathbf{h}^{(\ell-1)}) + \mathbf{r}^{(\ell-1)}, \qquad \mathbf{h}^{(\ell)} = \text{Mamba}(\text{LayerNorm}(\mathbf{r}^{(\ell)}))
  \label{eq:mamba_block}
\end{equation}
where $\mathbf{r}^{(\ell)}$ is the residual stream at block $\ell$ and $\mathbf{h}^{(0)}{=}\mathbf{h}_\text{frame}{+}\text{PE}$. Each Mamba block implements a selective state-space model, $h_t = \mathbf{A}(x_t) h_{t-1} + \mathbf{B}(x_t) x_t$, whose input-dependent matrices modulate temporal context in linear time over the length-$T$ sequence.

After the final block, mean pooling over $T$ frames and a two-layer MLP produce class logits; acting on scalars, all temporal operations are trivially rotation-invariant.

\paragraph{Why no inter-frame spatial matching.}
Temporal point cloud methods such as P4Transformer~\cite{fan2021p4transformer} and Mamba4D~\cite{mamba4d2024} construct spatio-temporal tubes via KNN or ball-query across consecutive frames, implicitly assuming that nearby points in adjacent frames correspond to the same surface region. Arbitrary per-frame $\mathrm{SO}(3)$ rotations, however, destroy these correspondences: a point's nearest neighbor in frame $t{+}1$ may lie on a different object part. We avoid this failure mode by pooling each frame independently to a global descriptor before temporal encoding, making the Mamba sequence invariant to any per-frame rotation. The cost is that orientation-\emph{dependent} motion cues (\eg heading and attitude changes) are discarded with the nuisance rotations; the gaps to the non-invariant baselines in \cref{tab:msr} bound, rather than isolate, the price of this choice, since they also reflect capacity and encoder differences. The loss is not fundamental: heading, attitude, and world-frame position can be re-injected as scalar attributes through the bridge's invariant channel (\cref{eq:split}) without breaking per-frame invariance---an extension left to future work.

\paragraph{Mamba vs.\ Transformer temporal encoding.}
A Transformer over the $T$ invariant frame descriptors would satisfy the same invariance constraint, and at $T{=}16$ the asymptotic gap ($O(T^2\!\cdot\!d)$ vs.\ $O(T\!\cdot\!d)$) is not by itself decisive. We adopt Mamba on causal-streaming grounds rather than claimed accuracy superiority: the unidirectional SSM ingests arriving frames into a fixed-size state, so per-track memory stays constant over unbounded monitoring horizons, whereas a causal-attention key--value cache grows with the horizon; both are negligible next to per-frame reconstruction (supplementary latency breakdown). Accuracy-wise, temporal context, rather than the choice of aggregator, carries the gain: $61.9\%$ from the last frame alone vs.\ $81.7\%$ for the full model (\cref{tab:components}), with mean pooling of the per-frame descriptors already at $80.9\%$; frame order adds a small, consistent margin: shuffling the frames costs the full model $2.9{\pm}1.7$\,pp over $K{=}10$ permutations, whereas mean pooling is permutation-invariant by construction (frame-order battery, sequence-length sweep, and per-class aggregator comparison in the supplementary).

\section{Experiments}
\label{sec:experiments}
\label{sec:results}

\subsection{3DGS Classification Benchmark}
\label{sec:benchmark}

No existing dataset combines Gaussian Splat representation, temporal dynamics, and aerial objects: ShapeSplat~\cite{ma_shapesplat_2025} provides 206K static ShapeNet~\cite{shapenet} objects, DeformingThings4D~\cite{li2021deformingthings4d} dynamic meshes without Gaussians, and bird--drone discrimination relies on radar micro-Doppler~\cite{rahman2018radar}, sound~\cite{anwar2019acoustic}, or 2D video~\cite{wosdetc} rather than 3D structure. Our benchmark occupies this intersection.

\noindent\textbf{AeroSplat-4D.}
We generate a synthetic temporal 3DGS dataset of aerial objects using NVIDIA IsaacSim~\cite{isaacsim2024}. The dataset spans four classes (bird, drone, airplane, helicopter) built from $91$ unique animated 3D assets (Sketchfab, GrabCAD; credits in the supplementary), partitioned into an \emph{identity-disjoint} train\slash val\slash test split of $46/21/24$ assets; the held-out split holds $8$ birds, $8$ drones, $4$ airplanes, and $4$ helicopters, and per-class accuracy is reported over these identities (\cref{tab:aero4d}). Each asset is rendered along a camera orbit at ten radii from $2$ to $280$\,m and two elevations ($\pm20^\circ$) from four posed cameras at $90^\circ$ azimuth spacing; every sequence has $30$ frames at $30$\,FPS, processed in $T{=}16$ contiguous-frame clips, and each Gaussian carries the full $14$-parameter representation.

\noindent\textbf{Feed-forward reconstruction (LGM).}
We reconstruct each frame into a full 3D Gaussian cloud with LGM~\cite{tang2024lgm}, a feed-forward multi-view-to-3DGS model: four posed $256{\times}256$ renders per frame yield $65{,}536$ raw Gaussians, which are opacity-pruned (opacity $<0.005$), farthest-point-subsampled, and randomly subset to $N{=}512$ Gaussians before classification (details in the supplementary) ($30.2$\,ms per frame on an RTX~5090). LGM is the front-end for every AeroSplat-4D result in the main paper; the supplementary repeats the benchmark and component tables on a second, labeled front-end (DepthSplat-OC, our object-centric adaptation of DepthSplat~\cite{xu2024depthsplat}) and gives generation and reconstruction details.

\subsection{Experimental Setup}
\label{sec:setup}

\noindent\textbf{Model.}
The spatial encoder uses $C{=}\archC$ channels, $\archBlocks$ VN-Transformer blocks, $\archHeads$ heads, and per-head dimension $\archDh$; the temporal module stacks $L_{\text{mamba}}{=}\archMamba$ Mamba blocks with hidden width $d_{\text{mamba}}{=}\archDmamba$. The architecture sits at the knee of a width/depth size--accuracy sweep run during development; a sequence-length sweep is in the supplementary. We evaluate two feature modes: positions-only $E(C)$ ($d_{\text{inv}}{=}0$) and the full Gaussian representation $E(X)$ ($d_{\text{inv}}{=}4$).

\noindent\textbf{Baselines.}
We retrain P4Transformer~\cite{fan2021p4transformer} and Mamba4D~\cite{mamba4d2024} on AeroSplat-4D and MSR-Action3D~\cite{li2010msraction3d} under identical per-dataset splits and hyperparameters; both use xyz-only input, while our model uses both $E(C)$ and $E(X)$.

\noindent\textbf{Training.}
Every AeroSplat-4D result (\cref{tab:aero4d,tab:bridge,tab:components} and the supplementary) uses one recipe and one split: $C{=}14$, $N{=}512$ Gaussians per frame ($N{=}1024$ in \cref{tab:aero4d}), $T{=}16$, AdamW (lr $10^{-3}$, weight decay $0.05$), cosine decay with a $3$-epoch warm-up, $50$ epochs, batch size $8$, cross-entropy with label smoothing $0.1$, dropout $0.05$, three seeds. MSR-Action3D is the one disclosed exception ($C{=}32$, $N{=}2048$, $T{=}24$, SGD as in the baselines' recipes). Augmentation and preprocessing details are in the supplementary. Training is per-seed deterministic: reported variance is over rotation trials and seeds, not training re-runs.

\subsection{Comparison to State of the Art}
\label{sec:sota}

Per-frame invariance of the bridge descriptors (\cref{sec:bridge}) is what feed-forward 3DGS reconstructions of freely moving birds and drones require, since their per-frame orientations are unpredictable.

\Cref{tab:aero4d} reports 4-class AeroSplat-4D classification under the four rotation protocols. Under the canonical \textbf{z/z} protocol the baselines exploit consistent training orientations and are at parity with ours (Mamba4D $82.6$ vs.\ our $80.7$), but they lose $34$--$40$\,pp the moment test orientations leave the training distribution (Mamba4D $82.6\!\to\!43.0$, P4Transformer $81.9\!\to\!48.0$ under \textbf{z/SO(3)}), falling toward the $33\%$ majority-class prior of the imbalanced held-out split; the per-frame stress test \textbf{z/SO(3)pf} degrades them further ($42.6$ and $38.8$). By contrast, MambaSplat-4D is \emph{flat across protocols by construction}: \textbf{E(C)} holds $76.5\%$ and \textbf{E(X)} $80.7\%$ on the three protocols sharing one trained checkpoint, and moves by at most $3.5$\,pp under whole-clip SO(3)/SO(3) training ($80.0\%$ and $81.4\%$), where it leads Mamba4D by $9.4$\,pp (by $38$\,pp under z/SO(3)); the baselines' SO(3)/SO(3) scores conflate architecture with augmentation capacity (Mamba4D $72.0\%$ vs.\ $82.6\%$ at z/z, below both our variants) and are comparable only within a protocol. Including all Gaussian attributes improves classification at a minimal parameter addition: \textbf{E(X)} leads positions-only \textbf{E(C)} on every protocol ($+4.2$\,pp $z$-trained, $+1.4$\,pp SO(3)/SO(3); \cref{tab:components}) for $+29$k parameters ($1.6\%$). The absolute ceiling reflects range, not orientation or a width bottleneck: stratified by orbit radius, \textbf{E(X)} reaches $89.6{\pm}2.7\%$ at $2$--$16$\,m and $89.4{\pm}1.6\%$ at $32$--$100$\,m but $60.9{\pm}8.0\%$ at $140$--$280$\,m ($3$ seeds), and the two farthest radii ($20\%$ of clips) account for half of all errors (supp.\ Sec.~6, Fig.~3), whereas a bottleneck in the bridge output would depress every bin alike.

\begin{table}[tbp]
  \centering
  \caption{\textbf{4-class AeroSplat-4D classification} (LGM, $N{=}1024$, $T{=}16$) under four rotation protocols; \textbf{z/SO(3)pf} rotates each frame independently. Left: mean video-level accuracy (\%) $\pm$ std over $3$ seeds $\times\,3$ rotation trials. Right: per-class accuracy (\%) at SO(3)/SO(3) over the held-out assets of \cref{sec:benchmark}. \textbf{E(C)}\,=\,positions only; \textbf{E(X)}\,=\,full attributes. Baselines are non-invariant, comparable only within a protocol.}
  \label{tab:aero4d}
  \small
  \setlength{\tabcolsep}{3.5pt}
  \renewcommand{\arraystretch}{0.9}
  \resizebox{\linewidth}{!}{%
  \begin{tabular}{l|cccc|cccc}
  \toprule
  & \multicolumn{4}{c|}{Accuracy} & \multicolumn{4}{c}{Per-class @ SO(3)/SO(3)} \\
  Model & z/SO(3)pf & z/z & z/SO(3) & SO(3)/SO(3) & Bird & Drone & Airpl. & Heli. \\
  \midrule
  Mamba4D~\cite{mamba4d2024} & $42.6 \pm 1.5$ & $\mathbf{82.6 \pm 1.3}$ & $43.0 \pm 0.8$ & $72.0 \pm 2.1$ & $85$ & $68$ & $\mathbf{78}$ & $49$ \\
  P4Transformer~\cite{fan2021p4transformer} & $38.8 \pm 1.7$ & $\underline{81.9 \pm 1.2}$ & $48.0 \pm 1.4$ & $67.7 \pm 0.2$ & $79$ & $69$ & $72$ & $39$ \\
  \midrule
  \textbf{MambaSplat-4D} E(C) & $\underline{76.5 \pm 5.7}$ & $76.5 \pm 5.8$ & $\underline{76.5 \pm 5.7}$ & $\underline{80.0 \pm 1.1}$ & $\mathbf{87}$ & $\underline{75}$ & $\underline{74}$ & $\underline{82}$ \\
  \textbf{MambaSplat-4D} E(X) & $\mathbf{80.7 \pm 1.2}$ & $80.7 \pm 1.2$ & $\mathbf{80.7 \pm 1.2}$ & $\mathbf{81.4 \pm 4.5}$ & $\mathbf{87}$ & $\mathbf{81}$ & $66$ & $\mathbf{86}$ \\
  \bottomrule
  \end{tabular}%
  }
\end{table}

\paragraph{Generalization to real point-cloud video (MSR-Action3D).}
\Cref{tab:msr} repeats the four-protocol evaluation on MSR-Action3D~\cite{li2010msraction3d}, a real, 20-class, xyz-only benchmark, as a generalization check beyond synthetic 3DGS. All three models are trained for $50$ epochs with SGD, matching the original protocols~\cite{fan2021p4transformer,mamba4d2024} rather than the AdamW schedule of AeroSplat-4D. Under the per-frame stress test \textbf{z/SO(3)pf} MambaSplat-4D holds $61.6\%$ while both baselines collapse toward the 20-class chance floor (P4Transformer $4.8\%$, Mamba4D $5.8\%$), the largest margin in this paper. This robustness is not free: in the canonical \textbf{z/z} setting the baselines outperform us (P4Transformer $77.9\%$, Mamba4D $79.4\%$, vs.\ $61.6\%$), since consistent training orientations let a non-invariant model exploit orientation-dependent motion cues that per-frame pooling discards (\cref{sec:temporal}). Under whole-clip \textbf{SO(3)/SO(3)} training, Mamba4D ($65.5\%$) is level with us ($64.2\%$), whereas P4Transformer does not learn the task under full $\mathrm{SO}(3)$ augmentation at this budget ($5.2\%$). Our accuracy is constant across the three $z$-trained protocols (all $61.6\%$): MSR-Action3D is xyz-only, \ie the rank-deficient $E(C)$ configuration, so this constancy is the empirical decision-invariance evidence for $E(C)$ (\cref{sec:bridge}); the residual leak stays below the reported precision, at the cost of a ceiling below the baselines' best case on this xyz-only, 20-class task.

\begin{table}[tbp]
  \begin{minipage}[t]{0.56\linewidth}
  \centering
  \caption{\textbf{Temporal classification on MSR-Action3D} (20 action classes, real depth-camera point clouds, xyz-only input, $N{=}2048$, $T{=}24$) under the four protocols of \cref{tab:aero4d}. All three models are trained for $50$ epochs with SGD. Mean video-level accuracy (\%) over $3$ seeds $\times\,3$ rotation trials.}
  \label{tab:msr}
  \footnotesize
  \setlength{\tabcolsep}{2.5pt}
  \resizebox{\linewidth}{!}{\begin{tabular}{l|cccc}
  \toprule
  Model & z/SO(3)pf & z/z & z/SO(3) & SO(3)/SO(3) \\
  \midrule
  Mamba4D~\cite{mamba4d2024} & $\underline{5.8}$ & $\mathbf{79.4}$ & $6.3$ & $\mathbf{65.5}$ \\
  P4Transformer~\cite{fan2021p4transformer} & $4.8$ & $\underline{77.9}$ & $\underline{10.0}$ & $5.2$ \\
  \midrule
  \textbf{MambaSplat-4D} & $\mathbf{61.6}$ & $61.6$ & $\mathbf{61.6}$ & $\underline{64.2}$ \\
  \bottomrule
  \end{tabular}}
  \end{minipage}\hfill
  \begin{minipage}[t]{0.41\linewidth}
  \centering
  \caption{\textbf{Computational cost} per sequence ($N{=}512$, $T{=}16$, batch size 1, RTX 5090 GPU). Synthetic random inputs; no dataset required.}
  \label{tab:efficiency}
  \footnotesize
  \setlength{\tabcolsep}{2.5pt}
  \resizebox{\linewidth}{!}{\begin{tabular}{@{}lrrr@{}}
    \toprule
    Method & \#Par.\,(M) & GFLOPs & ms\\
    \midrule
    P4Transformer~\cite{fan2021p4transformer} & 44.10 & 11.18 & 3.2 \\
    Mamba4D~\cite{mamba4d2024} & 109.77 & 101.58 & 44.6 \\
    \midrule
    MambaSplat-4D $E(C)$ & 1.85 & 8.39 & 3.2 \\
    MambaSplat-4D $E(X)$ & 1.88 & 19.51 & 3.9 \\
    \bottomrule
  \end{tabular}}
  \end{minipage}
\end{table}

\paragraph{Computational cost.}
Table~\ref{tab:efficiency} reports parameters, FLOPs, and per-sequence latency at the training operating point ($N{=}512$, $T{=}16$, RTX 5090). With ${\sim}\archParams$ parameters, MambaSplat-4D is more than an order of magnitude smaller than P4Transformer ($44.1$\,M) and Mamba4D ($109.8$\,M). Full-attribute $E(X)$ raises FLOPs and latency over $E(C)$ ($19.5$ vs.\ $8.4$ GFLOPs; $3.9$ vs.\ $3.2$\,ms) and above P4Transformer's ($11.2$ GFLOPs; $3.2$\,ms)---the price of equivariant attention over all $14$ attributes---but stays well below Mamba4D's cost ($101.6$ GFLOPs; $44.6$\,ms) while remaining SO(3)-invariant; the Mamba temporal encoder is linear in $T$.

\subsection{Ablation Studies}
\label{sec:ablation}

In \cref{tab:gs_ablation} we ablate individual Gaussian attributes on ModelSplat10/40 (3DGS reconstructions of ModelNet10/40 from ShapeSplat~\cite{ma_shapesplat_2025}) with the six feature modes of \cref{sec:lifting}, under three rotation protocols. Positions-only $E(C)$ is the weakest mode on both datasets ($81.3$ and $68.2\%$ under our VN-In bridge): it exposes only the Gaussian centroids---whose optimized layout is non-uniform~\cite{ma_shapesplat_2025}---and drops $K$ from $4$ to $1$ (Eq.~\ref{eq:lifting}), so the pooled feature is rank-deficient (\cref{sec:bridge}).\footnote{The rank-deficient $E(C)$ frame is ill-conditioned and not exactly invariant (negative control, \cref{sec:results}); on these static objects its residual leak is below $0.1\%$, so its $z/z$ and $z/\mathrm{SO}(3)$ columns coincide at the reported precision.}
SH color ($E(C,\text{SH})$) gives the largest single-attribute gain ($88.2\%/81.4\%$; ${+}7/{+}13$\,pp over $E(C)$); opacity ($E(C,O)$) adds ${\sim}2$\,pp on ModelSplat10 and ${\sim}6$\,pp on ModelSplat40~\cite{zhang2025macgs}; scale and rotation ($E(C,S,R)$) restore the full $K{=}4$ lifting basis (${+}5/{+}12$\,pp), though appearance remains more discriminative than geometry alone here. The full representation $E(X)$ is best under VN-In ($91.1\%/82.5\%$), with a ${\le}1.1$\,pp spread across protocols. The VNStdFeature bridge~\cite{deng_vector_2021} leads or ties in every mode (by up to ${\sim}5$/${\sim}8.5$\,pp), narrowing at $E(X)$ to ${\le}1.5$ and $3.5$--$3.8$\,pp (single seed; sub-$5$\,pp differences read as parity), but at a $25$--$41\times$ larger bridge+head budget ($26\times$/$25\times$ at $E(X)$). A separate capacity-matched re-run of this grid on ModelSplat (supplementary; shorter $200$-epoch recipe, its shared cells within $1.8$\,pp of \cref{tab:gs_ablation}) shows that the ordering follows the budget, not the bridge: at a matched ${\sim}27$k bridge the two are level on $E(X)$ on both datasets (largest gap $+2.4$\,pp for VNStdFeature at $p{=}50$ on ModelSplat40, inside single-seed noise); at a matched ${\sim}0.74$M bridge VNStdFeature is ahead by ${\sim}4$\,pp on ModelSplat40 $E(X)$ and by $3$--$8$\,pp on $E(C)$; and widening VN-In $27\times$ does not raise its accuracy ($81.8\to81.0$ at z/z). Finally, the xyz-only VN classifiers of~\cite{deng_vector_2021} retrained from Gaussian centers (bottom block of \cref{tab:gs_ablation}) show that VN-DGCNN reaches $92.3\%/88.1\%$ from positions alone: its edge convolutions supply a local-aggregation prior that our global-attention encoder lacks, worth more on static single objects than all $14$ attributes. These benchmarks are adjacent to, not the target of, our design; on temporal AeroSplat-4D, where neither VN baseline offers a temporal mechanism, VN-In matches VNStdFeature at $75\times$ fewer bridge parameters (\cref{tab:bridge}).

\begin{table}[tbp]
  \centering
  \caption{\textbf{3DGS feature ablation on ModelSplat10/40} ($\uparrow$\,\% under three protocols; seed $42$, $N{=}1024$, $300$ epochs; block headings give the range of measured bridge+head parameter counts of the static pipeline across the six modes) for the VN-In (ours) and VNStdFeature~\cite{deng_vector_2021} bridges, plus the two xyz-only VN classifiers of~\cite{deng_vector_2021} retrained from Gaussian centers ($E(C)$, VNStdFeature head, same protocol). VNStdFeature leads or ties in every mode at $25$--$41\times$ the bridge+head budget (matched comparison in the supplementary); VN-DGCNN's local-aggregation prior leads from centers alone.}
  \label{tab:gs_ablation}
  \footnotesize
  \setlength{\tabcolsep}{4pt}
  \renewcommand{\arraystretch}{0.88}
  \resizebox{0.92\linewidth}{!}{
  \begin{tabular}{@{}l ccc ccc@{}}
    \toprule
    & \multicolumn{3}{c}{\textbf{ModelSplat10}~\cite{shapenet, ma_shapesplat_2025}} & \multicolumn{3}{c}{\textbf{ModelSplat40}~\cite{shapenet, ma_shapesplat_2025}} \\
    \cmidrule(lr){2-4} \cmidrule(l){5-7}
    \textbf{Method} & \textbf{z/z} & \textbf{z/SO(3)} & \textbf{SO(3)/SO(3)} & \textbf{z/z} & \textbf{z/SO(3)} & \textbf{SO(3)/SO(3)} \\
    \midrule
    \multicolumn{7}{@{}l}{\emph{VN-In bridge (ours), 15.5k--37.6k bridge+head params}}\\
    \quad $E(C)$ & $81.3$ & $81.3$ & $81.4$ & $68.2$ & $68.2$ & $68.7$ \\
    \quad $E(C, O)$ & $83.3$ & $83.3$ & $82.4$ & $73.9$ & $73.9$ & $75.3$ \\
    \quad $E(C, SH)$ & $88.2$ & $88.2$ & $88.1$ & $\underline{81.4}$ & $\underline{81.4}$ & $81.0$ \\
    \quad $E(C, S, R)$ & $86.2$ & $86.2$ & $87.3$ & $80.5$ & $80.5$ & $79.0$ \\
    \quad $E(O, C, S, R)$ & $\underline{89.1}$ & $\underline{89.1}$ & $\underline{89.2}$ & $81.2$ & $81.2$ & $\underline{82.4}$ \\
    \quad $E(X)$ & $\mathbf{91.1}$ & $\mathbf{91.1}$ & $\mathbf{90.0}$ & $\mathbf{82.5}$ & $\mathbf{82.5}$ & $\mathbf{82.9}$ \\
    \midrule
    \multicolumn{7}{@{}l}{\emph{VNStdFeature bridge~\cite{deng_vector_2021}, 0.63M--0.94M bridge+head params}}\\
    \quad $E(C)$ & $84.7$ & $84.7$ & $84.5$ & $75.7$ & $75.7$ & $75.8$ \\
    \quad $E(C, O)$ & $86.7$ & $86.7$ & $87.2$ & $82.4$ & $82.4$ & $81.7$ \\
    \quad $E(C, SH)$ & $89.3$ & $89.3$ & $88.2$ & $84.5$ & $84.5$ & $\underline{84.8}$ \\
    \quad $E(C, S, R)$ & $88.7$ & $88.7$ & $89.8$ & $84.8$ & $84.8$ & $83.9$ \\
    \quad $E(O, C, S, R)$ & $\underline{89.9}$ & $\underline{89.9}$ & $\underline{91.1}$ & $\underline{85.7}$ & $\underline{85.7}$ & $\underline{84.8}$ \\
    \quad $E(X)$ & $\mathbf{91.1}$ & $\mathbf{91.1}$ & $\mathbf{91.5}$ & $\mathbf{86.0}$ & $\mathbf{86.0}$ & $\mathbf{86.7}$ \\
    \midrule
    \multicolumn{7}{@{}l}{\emph{xyz-only VN classifiers~\cite{deng_vector_2021}, retrained from Gaussian centers}}\\
    \quad VN-DGCNN, $E(C)$ & $\mathbf{92.3}$ & $\mathbf{92.3}$ & $\mathbf{91.6}$ & $\mathbf{88.1}$ & $\mathbf{88.1}$ & $\mathbf{88.4}$ \\
    \quad VN-PointNet, $E(C)$ & $86.5$ & $86.7$ & $89.0$ & $79.9$ & $80.0$ & $81.5$ \\
    \bottomrule
  \end{tabular}
  }
\end{table}

\paragraph{Invariant bridge.}
We isolate the equivariant-to-scalar bridge on AeroSplat-4D, swapping only the invariant-extraction module and matching capacity \emph{in the bridge}: with the encoder and $C$ fixed, the whole-model difference between the two learned frames is the bridge itself, so \cref{tab:bridge} reports measured bridge-only counts and pairs each arm with a budget-matched counterpart. At a matched ${\sim}27$k bridge, VN-In leads VNStdFeature~\cite{deng_vector_2021} on every seed ($80.1$ vs.\ $69.4$; per-seed margins $+9.0$, $+7.5$, $+15.9$\,pp, mean $+10.7$\,pp, with a large seed spread). At a matched $2.05$M bridge the two are at parity ($84.2{\pm}0.4$ vs.\ $80.7{\pm}2.8$, inside our $5$\,pp rule), and VN-In plateaus by $H{=}256$ ($83.8{\pm}3.5$ at $361$k): VNStdFeature needs ${\sim}75\times$ the bridge budget to reach the accuracy VN-In attains at $27$k. The non-learned bridges trail VN-In by $8$--$17$\,pp at the same budget (L2-norm $63.2$, PCA-frame $63.1$, Gram $70.2$, distance $71.8$; $3$ seeds), and only the two norm-based ones fall below the matched-small VNStdFeature.

\begin{table}[tbp]
  \begin{minipage}[t]{0.54\linewidth}
  \centering
  \caption{\textbf{Bridge ablation, capacity-matched in the bridge} on AeroSplat-4D (LGM, $E(X)$, $N{=}512$, $T{=}16$). Only the bridge width varies (VN-In frame-MLP width $H$; VNStdFeature branch widths); trained without rotation augmentation, so \{none, $z$, SO(3)\} coincide. \textbf{\#Bridge}\,=\,measured bridge-only parameters; \emph{(m)}\,=\,arm matched to its pair. Video-level accuracy (\%) $\pm$ std over $3$ seeds.}
  \label{tab:bridge}
  \footnotesize
  \setlength{\tabcolsep}{3pt}
  \resizebox{\linewidth}{!}{\begin{tabular}{@{}lrc@{}}
    \toprule
    Bridge & \#Bridge & Acc.\ (none\,$=$\,$z$\,$=$\,SO(3)) \\
    \midrule
    \textbf{VN-In (ours)} & $27{,}270$ & $80.1 \pm 6.6$ \\
    VNStdFeature~\cite{deng_vector_2021} \emph{(m)} & $27{,}386$ & $69.4 \pm 5.1$ \\
    \midrule
    \textbf{VN-In} \emph{(m)}, $H{=}633$ & $2{,}048{,}924$ & $\mathbf{84.2 \pm 0.4}$ \\
    VNStdFeature~\cite{deng_vector_2021} & $2{,}048{,}618$ & $80.7 \pm 2.8$ \\
    \midrule
    \textbf{VN-In}, $H{=}256$ & $361{,}472$ & $\underline{83.8 \pm 3.5}$ \\
    \bottomrule
  \end{tabular}}
  \end{minipage}\hfill
  \begin{minipage}[t]{0.43\linewidth}
  \centering
  \caption{\textbf{Component ablation} on AeroSplat-4D (LGM, full $E(X)$ pipeline, $N{=}512$, $T{=}16$); each row removes one component. Video-level accuracy (\%) $\pm$ std over $3$ seeds. The no-bridge variant feeds the flattened pooled VN features (non-invariant scalars) to the SSM.}
  \label{tab:components}
  \footnotesize
  \setlength{\tabcolsep}{3pt}
  \resizebox{\linewidth}{!}{\begin{tabular}{@{}lc@{}}
    \toprule
    Configuration & Accuracy \\
    \midrule
    \textbf{Full MambaSplat-4D} $E(X)$ & $\mathbf{81.7 \pm 2.8}$ \\
    \quad $E(C)$ (positions only) & $76.0 \pm 4.1$ \\
    \quad w/o VN-In bridge (scalar Mamba) & $71.4 \pm 18.1$ \\
    \quad w/o Mamba (bridge + mean pool) & $\underline{80.9 \pm 7.6}$ \\
    \quad w/o temporal (last frame) & $61.9 \pm 14.5$ \\
    \bottomrule
  \end{tabular}}
  \end{minipage}
\end{table}

\paragraph{Component ablation.}
\Cref{tab:components} removes one component at a time from the full $E(X)$ pipeline. Removing the VN-In bridge (feeding the non-invariant pooled scalars to the temporal model) does not prevent learning, but costs ${\sim}10$\,pp and makes training unstable across seeds ($71.4{\pm}18.1$ vs.\ $81.7{\pm}2.8$): the bridge buys accuracy and seed stability, besides the invariance guarantee. Full attributes $E(X)$ improve over positions-only $E(C)$ by $5.7$\,pp ($81.7$ vs.\ $76.0\%$). Replacing Mamba with mean pooling of the per-frame bridge descriptors is at parity in aggregate ($80.9{\pm}7.6$): invariant per-frame pooling already captures the accumulation of evidence across frames, so we adopt Mamba on the causal-streaming grounds of \cref{sec:temporal} rather than for aggregate accuracy. Classifying from the last frame alone drops to $61.9\%$, so the model exploits multi-frame context (frame-order battery and sequence-length sweep in the supplementary). Every variant except the rank-deficient $E(C)$ frame is invariant to floating-point precision (and that leak does not change accuracy at the reported precision), so the none/$z$/SO(3) columns coincide; we report the shared value.

\paragraph{Empirical invariance.}
We verify the guarantee numerically. Evaluating fixed $E(X)$ checkpoints over $100$ random SO(3) rotations $\times\,32$ clips $\times\,3$ seeds ($9{,}600$ forward passes), the worst-case logit drift is $\Delta_\text{max}{=}8.1\times10^{-5}$ with a $0\%$ argmax-flip rate (\cref{eq:full_invariance}); the z/z and z/SO(3) protocols are correspondingly indistinguishable for $E(X)$ (\cref{tab:aero4d}), whereas the non-invariant Mamba4D and P4Transformer differ by $40$ and $34$\,pp between them. The drift is \emph{not} automatically negligible: removing the quaternion lifting axes leaves the pooled feature rank-deficient and the frame ill-conditioned (\cref{sec:bridge}), so positions-only $E(C)$ leaks ($\Delta_\text{max}{=}0.29$, nonzero flip rate), a built-in negative control. Decision invariance nevertheless holds for $E(C)$ at the reported precision: its z/SO(3)pf, z/z, and z/SO(3) columns coincide to within $0.1$\,pp in \cref{tab:aero4d,tab:msr}.

\paragraph{Limitations.}
The rotation protocols apply a synthetic $\bR$ to Gaussians reconstructed, pruned, and subsampled offline. They verify the algebra of \cref{eq:projection,eq:full_invariance}, not robustness to reconstruction variability: a feed-forward reconstructor viewing the same object from another camera orientation returns a different Gaussian set, not a rotated one. AeroSplat-4D is also small: with $24$ held-out assets one asset is worth $4.2$\,pp, which is why differences under ${\sim}5$\,pp are read as parity throughout. 

\section{Conclusion}

We addressed three gaps in classifying 3DGS under arbitrary orientations: incomplete attribute use, no guaranteed rotation invariance, and no temporal architecture. Gaussian Lifting recovers the richness that centroid-only methods discard ($E(C)$ vs.\ $E(X)$, \cref{tab:gs_ablation}); the VN-In bridge at the equivariant-to-scalar boundary is invariant for any learned frame and recovers up to the $3C{-}3$ bound with a compact frame; and per-frame pooling before Mamba keeps the temporal descriptor invariant. On four-class AeroSplat-4D, MambaSplat-4D holds $80.7\%$ across the $z$-trained protocols where the baselines fall to $43$--$48\%$, and all Gaussian attributes improve classification at minimal parameter cost (\cref{tab:aero4d}). We hope the VN-In bridge, the generation pipeline, and AeroSplat-4D serve as reusable building blocks for 3DGS understanding.

\medskip\noindent\textbf{Acknowledgements.}
This work was sponsored by Lumiad (Utrecht, NL); we thank Wim Bos, CEO and owner of Lumiad, for funding and supporting the project. We thank the 3D model authors credited in the dataset release.

\bibliographystyle{splncs04}
\bibliography{main}
\end{document}